\documentclass[11pt,a4paper]{article}

\usepackage{medwm}

\title{Towards a medical world model:\\ architecture, roadmap and endgame}
\author[1]{Xiaofan~Zhang}
\author[2]{Hongsheng~Li}
\author[3]{Qi~Dou}
\author[4]{Xiangde~Luo}
\author[5]{Jingsheng~Lin}
\author[6]{Xiaolong~Qi}
\author[7]{Kang~Li}
\author[8,*]{Jiahong~Dong}
\author[9,*]{Xianqun~Fan}
\author[10,*]{Dimitris~Metaxas}
\author[11,*]{Guang~Ning}
\author[1,*]{Shaoting~Zhang}
\affil[1]{Qing Yuan Research Institute, Shanghai Jiao Tong University, Shanghai, China}
\affil[2]{Department of Electronic Engineering, The Chinese University of Hong Kong, Hong Kong SAR, China}
\affil[3]{Department of Computer Science and Engineering, The Chinese University of Hong Kong, Hong Kong SAR, China}
\affil[4]{Department of Radiation Oncology, Stanford University School of Medicine, Stanford, CA, USA}
\affil[5]{Ruijin Hospital, Shanghai Jiao Tong University School of Medicine, Shanghai, China}
\affil[6]{Department of Radiology, Zhongda Hospital, Medical School, Southeast University, Nanjing, China}
\affil[7]{West China Biomedical Big Data Center, West China Hospital, Sichuan University, Chengdu, China}
\affil[8]{Hepatopancreatobiliary Center, Beijing Tsinghua Changgung Hospital, School of Clinical Medicine,
  Tsinghua University, Beijing, China}
\affil[9]{Department of Ophthalmology and State Key Laboratory of Eye Health, Shanghai Ninth People's
  Hospital, Shanghai Jiao Tong University School of Medicine, Shanghai, China}
\affil[10]{Department of Computer Science, Rutgers University, Piscataway, NJ, USA}
\affil[11]{Department of Endocrine and Metabolic Diseases, Shanghai Institute of Endocrine and Metabolic
  Diseases, Ruijin Hospital, Shanghai Jiao Tong University School of Medicine, Shanghai, China}
\affil[*]{Corresponding authors, listed in alphabetical order of surname: dongjiahong@mail.tsinghua.edu.cn (J.D.),
  fanxq@sjtu.edu.cn (X.F.), dnm@cs.rutgers.edu (D.M.), gning@sibs.ac.cn (G.N.), zhang.shaoting@sjtu.edu.cn (S.Z.).}
\mwmversion{Version 1.0}
\date{8 December 2026}

\begin{document}
\maketitle

\begin{abstract}
\noindent  Artificial intelligence (AI) systems can now interpret medical images, take a patient history through dialogue and, increasingly, act as agents. To learn from the consequences of their actions, these agents need an environment that can simulate those consequences. Patient care offers little room for learning by trial and error.
Medicine has used simulation for decades to practice encounters, rehearse procedures and study how patients respond to treatment. It also organizes its knowledge into practice, form and function. We argue that medicine's simulators and this division of its knowledge, combined with recent advances in world models, define the architecture of a
medical world model. It has three layers that follow this division: an interactive layer for encounters
and procedures, a structural layer for anatomy, and a dynamic layer for physiology and the course of
health and disease over time. Each layer is checked against the discipline it draws on, and approaches to world modeling from AI and from medicine can each contribute to one or more layers. Models of each layer, now mostly built and used separately, would first be coupled decision by decision and then integrated into one jointly learned model. The endgame is a model from which a digital twin can be made for each person and updated as their condition changes. On that twin, a treatment's outcome over days, months and years could be forecast before it is given. The same model could also be sampled as a
virtual population or populated with a hospital's patients, staff and resources, to serve drug and device development, the training of clinicians, the
testing of AI agents and the organization of care.
\end{abstract}

\section{Introduction}

Each recent wave of artificial intelligence (AI) in medicine has added a capability. Vision foundation models now read retinal photographs, optical coherence tomography scans
and histology slides \cite{zhang2024medfm,zhou2023retfound,chen2024uni,xiang2025musk,luo2026elf,luo2026nnmil}. Large language models can now
answer clinical questions and take a history \cite{singhal2023,tu2025}, and generalist models promise to
combine these abilities in one system \cite{moor2023}. Agents, built on language models, are being
designed to act: to order tests, use tools and carry out multistep tasks \cite{qiu2024agentic,gao2024agents},
and embodied AI systems extend action into the physical world, including surgical robotics
\cite{kim2025srth,long2025surgical,cosmossurg2025,surgworld2025}.

Agents are the first of these systems that need a world to act in. A model that reads an image
interprets what is already there. An agent that asks questions, orders tests or moves an instrument
changes what will be observed next, and must learn what its actions lead to. In games and
robotics, agents gather those consequences in a simulator or a learned world model. A world model
predicts how the state of an environment changes after each action and what can be observed of it, so that an agent can explore actions in it before acting for real \cite{ha2018,lecun2022,hafner2025}. In medicine, an
action is anything that can be chosen and changes the patient or what is known about them: a question,
a test, a drug, an operation, a motion of a surgical robot. Few of these actions can be tried freely on patients for the sake of learning, and
clinicians face the same limit. Before a major liver resection, a surgeon must judge whether the remnant liver will sustain
the patient, because liver failure after resection can be fatal \cite{mullen2007}. Surgeons measure the
future remnant on CT and test the liver's function before surgery, but how a given
resection will change the remnant's function, and the portal pressure it will face, is not routinely
predicted.
A medical world model would give agents an environment in which to learn and clinicians a way to compare treatments
before choosing one.

Medicine has, in fact, been simulating parts of the patient for decades: glucose and insulin
\cite{kovatchev2009}, blood flow in the liver \cite{golse2021}, the electrical activity of the heart
\cite{boyle2019} and the exposure of each patient to a drug \cite{zhao2011pbpk}. Most of these are mechanistic models, whose equations encode known
physiology and physics and whose parameters are estimated from population or individual data. Many
have been validated, but most were built for one organ and one disease. A model of the whole person,
kept up to date with their data, has become a goal of personalized medicine under the name of the
digital twin \cite{laubenbacher2024}.

The two lines are now meeting. Several reviews and perspectives on medical world models appeared between late 2025 and 2026, organizing the emerging work by capability, by biological scale or
by stage of the modeling pipeline \cite{qazi2025,liu2026,chen2026,wang2026,noori2026}.
We start from more concrete questions. When a surgeon moves the line of a liver resection, planning
software recomputes the remnant's volume, but which model recomputes the flow through it and the
function that follows, and how would we know where an inaccurate prediction arose? And when a person with diabetes
changes how they eat, which model carries that change through their own glucose control to their retina
and kidneys over the following decade? Answering such questions needs an architecture that medicine can recognize and AI can build, and we propose one. A medical world model, in our view, represents the patient in three
layers (interactive, structural and dynamic) that follow the way medicine divides its knowledge into
practice, form and function. Each layer is checked against the discipline that studies it: clinical
practice, anatomy or physiology. Approaches to world modeling from AI, like modeling traditions from medicine and engineering, can each contribute
to one or more layers (Figs.~\ref{fig:architecture} and~\ref{fig:schools}). The
roadmap follows from the architecture: it runs from separate layers, through layers coupled one decision at a time, to integrated layers, learned jointly and computed from one shared state (Fig.~\ref{fig:roadmap}).
Its endgame is a model learned across patients from which a twin can be made for each person and kept up to date over a lifetime. Virtual populations and hospital twins are its other instances
(Figs.~\ref{fig:architecture}b and~\ref{fig:applications}). Terms used across AI and medicine are
defined in Supplementary Table~\ref{tab:glossary}.

\section{A three-layer architecture}
\label{sec:architecture}

\begin{figure}[t]
  \centering
  \includegraphics[width=\textwidth]{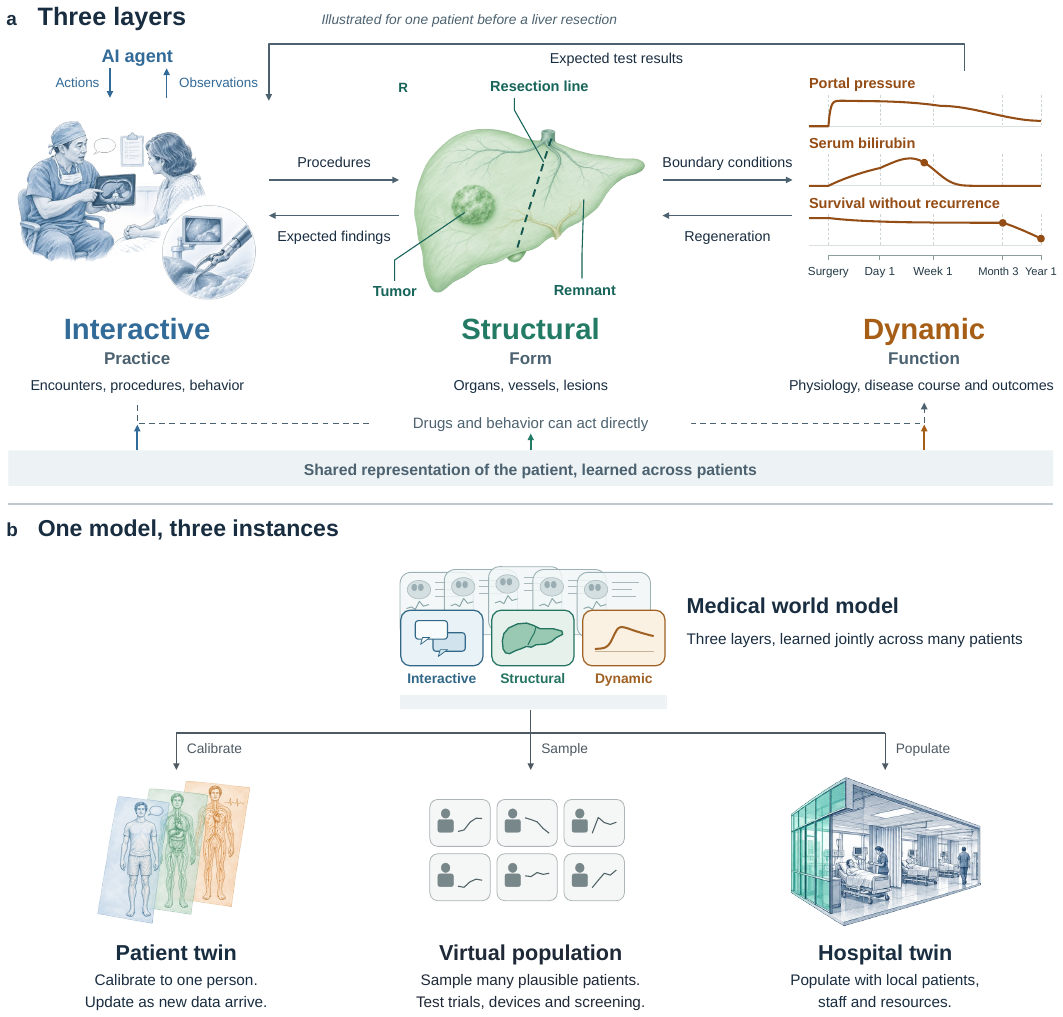}
  \caption{\textbf{Architecture of a medical world model.} \textbf{a}, The three layers,
  illustrated for one patient before a right hepatectomy. The inset in the interactive layer shows a
  robotic instrument and its endoscopic view. The liver is shown from the front, so the patient's right side, marked R, is on the reader's left. The dynamic curves are schematic, on a compressed time axis, with dots marking horizons at which a
  prognosis is read. Labeled arrows show how a change in one layer propagates to the others, and the dashed path shows that drugs and behavior can act on physiology without first altering anatomy.
  Arrows rising from the shared representation show that all three layers start from one encoding of
  the patient. \textbf{b}, Learned across
  many patients (stacked cards), the same layers form one model from which three instances are made: a
  patient twin, a virtual population and a hospital twin.}
  \label{fig:architecture}
\end{figure}

\begin{figure}[tbp]
  \centering
  \includegraphics[width=\textwidth]{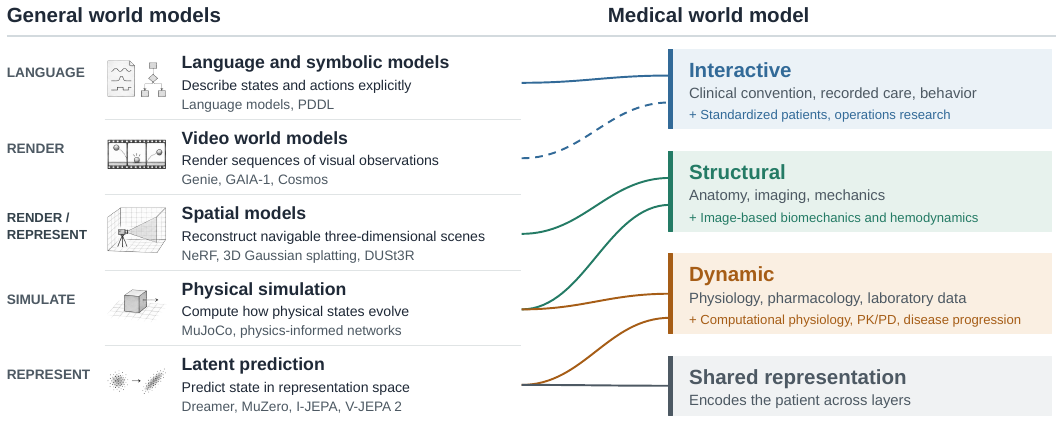}
    \caption{\textbf{Existing world-modeling approaches mapped onto the architecture.}
  Five approaches to general world modeling and their illustrative roles in a medical world model.
  Render and simulate are functional categories adapted from Li \cite{li2026taxonomy}, and language and represent mark further modeling choices. Spatial models render and represent anatomy but do not
  by themselves simulate how tissue or flow responds, whereas physical simulation contributes to both the
  structural and the dynamic layer. The dashed link supplies visual observations to embodied agents acting through the interactive layer. Latent prediction also learns how a state evolves after an action, and so contributes to the dynamic
  layer as well as to the shared representation (gray band).
  Each colored band names a medical layer and the knowledge used to check it, and lines marked + list the traditions from medicine and engineering that work alongside the AI approaches linked to each layer (Supplementary
  Table~\ref{tab:traditions}). PDDL, Planning Domain Definition Language; PK/PD, pharmacokinetic and
  pharmacodynamic.}
  \label{fig:schools}
\end{figure}

We organize the medical world model around three disciplines by which medicine itself is
taught: clinical skills concern what is done in practice, morphology describes the form of the body,
and physiology explains how it functions over time. These give the interactive, structural and dynamic
layers their objects of study (Fig.~\ref{fig:architecture}a) and their standards of validation
(Fig.~\ref{fig:schools} and Supplementary Table~\ref{tab:layers}). Predicted encounters and procedures
are checked against clinical convention, recorded care and observed behavior; predicted anatomy against
anatomical knowledge, imaging and mechanics; predicted function against physiology, pharmacology and
laboratory or monitoring data. The layers are defined by what they predict, not by the data they use.
For example, one preoperative CT serves all three: it gives the structural layer the remnant and the
vessels a resection would leave, the dynamic layer signs of how the liver functions now, such as an
enlarged spleen that points to raised portal pressure, and the interactive layer the findings the
surgeon discusses with the patient.
Each layer also spans scales: the structural and dynamic layers run from molecules and cells to organs
and the whole body, and the interactive layer from one patient to a care team and a hospital.

AI offers several ways to build these layers. Approaches to world modeling represent the world in
different forms: words and symbols, pixels
and video, three-dimensional scenes, latent states or physical equations
\cite{ding2025survey,xing2025,sail2026}. Medicine need not choose among them: each captures part of what
is needed to rehearse care for a patient, and each has a role in this architecture
(Fig.~\ref{fig:schools} and Supplementary Table~\ref{tab:traditions}).

\subsection{Interactive layer}
\label{sec:interactive}
The interactive layer simulates what is said, ordered and done in care, and what is observed in
return. Part of it is a sequence of exchanges and events: how a patient with a given condition answers a
question, what a test returns and how a care pathway unfolds. Part of it is physical: how an instrument
moves in the operative field, how a probe is placed during an examination and how a specimen is handled at the
bench. Its state includes dialogue and care events, the behavioral, psychological and
social context that shapes what patients do, and the position of instruments and devices as an agent
sees them. It is the counterpart, for an AI system, of the standardized patients, skills laboratories
and procedural simulators in which clinicians practice before they treat real patients \cite{barrows1993,issenberg2005} (Fig.~\ref{fig:schools}). Actions enter the world model here and observations return here. The
layer must therefore predict what an action reveals as well as pass on what it changes, because a test
is often ordered for what it reveals rather than for what it changes.

Language and symbolic world models suit these exchanges and events \cite{hao2023rap,wong2023word}.
Simulated consultations and diagnostic cases \cite{tu2025,schmidgall2024agentclinic,nori2025sdbench},
simulated hospitals \cite{li2024agenthospital} and generative models of patient trajectories
\cite{kraljevic2024,mu2026} each simulate part of this layer, and clinical environment simulators have been proposed for evaluating agents over
the course of care \cite{luo2026}. Operations research has long simulated the pathway itself, with its
queues, beds and delays \cite{brailsford2009,monks2012}. Video
world models suit the physical side, rendering what a camera or endoscope would show after an action
\cite{bruce2024genie,cosmos2025}, including in surgery \cite{cosmossurg2025,surgworld2025}. A realistic
view does not guarantee a physically plausible consequence \cite{kang2025}. In this architecture, the
consequences of a physical action are shared with the other two layers. When a robotic instrument
retracts tissue, the interactive layer tracks the instrument and the view, the structural layer the
deformation and the dynamic layer any bleeding.

\subsection{Structural layer}

The structural layer represents the anatomy of the individual patient: organs, vessels and lesions, with
their geometry and material properties. Much of the medical imaging AI of the past decade estimates
this state, segmenting and reconstructing organs, vessels and lesions from images and pathology
slides \cite{lei2025medlsam,wang2025volumefusion}. Surgeons already act on this state: in orbital decompression for thyroid eye disease,
navigation registers the patient's CT to the operative field to guide where bone is removed, and has
been associated with better outcomes than decompression without it \cite{zhang2023orbitnav}. Two
further traditions build on this state.
Spatial models from AI reconstruct navigable three-dimensional scenes from images
\cite{mildenhall2020nerf,kerbl2023} and have been adapted to deforming tissue in endoscopic video
\cite{wang2022endonerf}, and learned motion models track how the heart wall deforms through each beat
in ultrasound and MRI \cite{ye2023sequencemorph}. Image-based biomechanics from engineering computes the stresses
and deformations of a patient's own geometry, and image-based hemodynamics the flow through it
\cite{taylor2013}, where structure meets function (Fig.~\ref{fig:schools}). Models built from the
liver's vessels on CT or MRI assess portal pressure, which otherwise has to be measured through a
catheter \cite{qi2019vhvpg,wang2023csph,wang2025vasomics}.
The layer predicts how structure changes when tissue is cut, ablated or embolized or a device is
implanted, and how lesions grow or shrink. Deep-learning models have begun to predict structure after an
intervention directly, such as the response of a liver tumor to alternative embolization plans
\cite{mewm2025}. In stroke, they have predicted the final infarct given whether blood flow to the brain
was restored (reperfusion) \cite{debs2021,yang2026}, and in ophthalmology a prognostic world model
imagines the anatomy of the retina under alternative treatments \cite{yan2026orbit}. So far, each of
these predictions has been made for one organ and one kind of treatment.

\subsection{Dynamic layer}

The dynamic layer represents how a person's function, health and disease evolve over time, from
physiological signals that change in seconds, through organ function over days and weeks, to the
course of health and disease over years. Run forward under a chosen treatment, in what is called a rollout, the world model gives a prognosis
under that treatment, read from this layer at a chosen time: liver failure in the days after
resection \cite{rahbari2011}, survival at 90 days, recurrence at a year, loss of kidney function over a
decade. To compare treatments, a clinician needs a prognosis under each option. Most prognostic models do not
give one: they are developed to predict outcomes under the care patients happened to receive, not under
the treatment being considered \cite{vangeloven2020}. The layer builds on a long tradition of physiological simulation, including models of
glucose and insulin \cite{kovatchev2009,dallaman2014}, of pharmacokinetics \cite{sheiner1997,zhao2011pbpk} and of cardiac electrophysiology \cite{boyle2019}. In this layer, physical simulation from AI and computational physiology from medicine work side by side (Fig.~\ref{fig:schools}): both evolve a state under governing equations
\cite{hunter2003,viceconti2016,niederer2019,raissi2019pinn}. Disease-progression models reconstruct the long course of a disease, including its stages and
subtypes, from short follow-up or cross-sectional data \cite{jedynak2012,young2018}. Most of these models cover
one organ system or one disease.

\subsection{Dependencies between layers}

Each layer answers part of what a surgical team must follow through a liver resection: what is
planned and what is actually removed, what remains, and whether it will sustain the patient. A model of
the interactive layer can follow the plan as it is proposed, changed during the operation and checked
by tests afterwards, but not what the resection leaves behind. An anatomical model can show the remnant, but not how it will function. A physiological model can project liver function, but only for a remnant that another
model supplies. All three are needed, joined, because the layers depend on one another
(Fig.~\ref{fig:architecture}a). Actions enter through the interactive layer, where they are ordered and
carried out. A resection changes structure: the resection line defines the remnant and the vessels it
keeps. Structure sets the boundary conditions of function: together with the blood flowing into the liver, the vessels that remain constrain portal pressure and flow. Changes in structure and function return to the interactive layer as findings, such as the remnant
seen on a postoperative scan and the bilirubin and clotting tests in the days after surgery. Influence also runs back from function to structure, as when the remnant regenerates
over the following weeks, and some actions bypass anatomy, as when chemotherapy given before surgery impairs
liver function without changing the liver's shape.

A prognosis for a liver resection is therefore a property of the layers together, not of any one
of them. Whether the patient develops liver failure depends on the remnant and on how it functions. Postoperative bilirubin and the international normalized ratio (INR), a measure of how quickly blood
clots, are the
observations against which that course is checked, and by
which liver failure is defined \cite{rahbari2011}. Whether the patient returns to work depends also on their
behavior, support and circumstances, which the interactive layer represents. Joining the layers, for the same patient, at the same time and under the same action,
is what turns three models into a world model.

\subsection{Shared representation}
\label{sec:shared}

The three layers draw on the same patient's records and conversations, images, signals and test
results. Beneath them lies a shared representation, one encoding of the patient's history from which all three start
(Fig.~\ref{fig:architecture}a). Such an encoding has to span these kinds of data, whereas many medical foundation models learn encodings of one modality at a time, such as retinal photographs
or pathology slides \cite{zhou2023retfound,chen2024uni}. It also has to support prediction of what
follows an action, not only description of what is present. Latent dynamics models from model-based
reinforcement learning learn how such a state evolves after each action
\cite{ha2018,schrittwieser2020muzero,hafner2025}, and joint-embedding predictive architectures learn the
representation itself by predicting hidden or future parts of the input in representation space rather
than in pixels \cite{lecun2022,assran2025vjepa2}. An encoding that spans all of a patient's data and
supports prediction after an action, as the three layers require, has yet to be shown.

\section{A staged roadmap}
\label{sec:roadmap}

\begin{figure}[t]
  \centering
  \includegraphics[width=\textwidth]{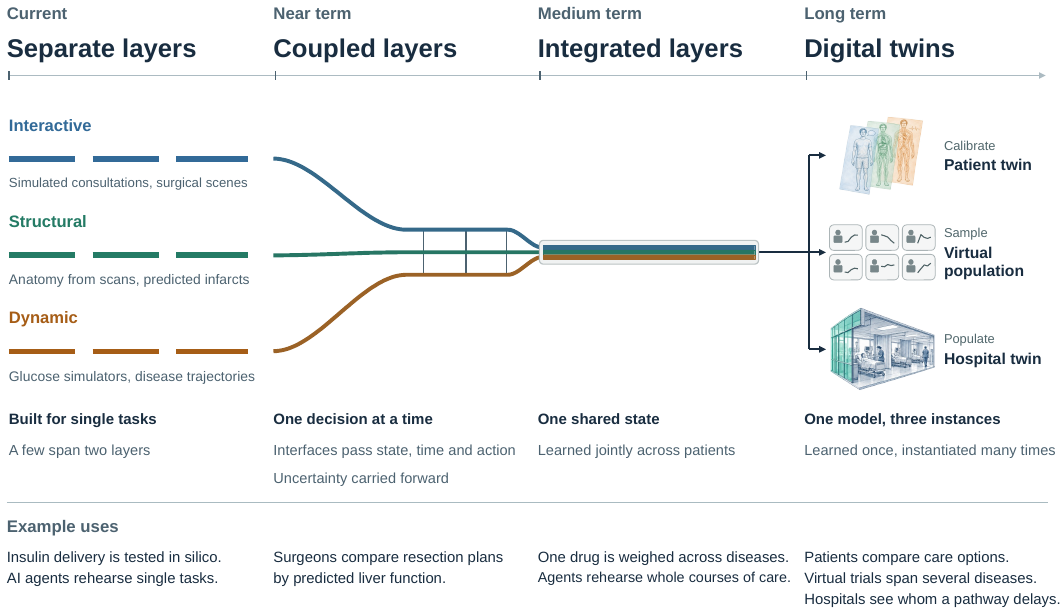}
  \caption{\textbf{Roadmap toward a medical world model.} Dashed segments are models built for one
  task within one layer. The ties between lines are interfaces, which pass the patient's state, the time
  and the action between layers and carry uncertainty forward. The single band is one shared state from
  which every layer is computed. The long-term instances are those of Fig.~\ref{fig:architecture}b, and
  the lower row gives example uses at each stage.}
  \label{fig:roadmap}
\end{figure}

Each layer already has precursors, and some of them guide care. Almost all, however, were built and
validated for one task within one layer, whereas the consequences of a decision run across layers, as
in the liver resection of Fig.~\ref{fig:architecture}a. The roadmap therefore follows how far the
layers are joined (Fig.~\ref{fig:roadmap}). Today they are mostly separate. In the near term they are coupled
one decision at a time, through interfaces built for that decision. In the medium term they are
integrated: trained jointly, with every layer computed from one shared state of the patient. In the long term the
integrated model is instantiated (Fig.~\ref{fig:architecture}b): calibrated to one person as a patient
twin, sampled as a virtual population, or populated with a hospital's patients, staff and resources as
a hospital twin.

Each stage also brings new users. Today, agents rehearse single tasks in simulated consultations,
which rely mainly on the interactive layer. A failure in rehearsal harms no one and can be examined
before the agent is deployed. Coupled layers let clinicians inform one defined decision, for which
prospective evidence can be gathered. Integrated layers let agents and clinicians rehearse whole courses
of care rather than single decisions. Twins make patients direct users, and they come last because no
clinician then stands between the model's advice and the choice it informs.

Two design criteria apply at every stage. The first is that the model stays consistent. Its layers
describe the same patient: when the structural layer has computed a remnant, the dynamic layer
simulates flow through that remnant and no other. Its forecasts agree with one another: a 48-hour
forecast matches two successive 24-hour forecasts made under the same plan of care. And it follows the
patient: when a test result arrives, the forecast moves toward it rather than continuing on its own
course. The second is that models built now remain usable later. A model that predicts liver failure
only as a risk score can serve today's decision but cannot be connected to other layers. One that also
reports the remnant and the portal pressure it expects can be coupled later, and couplings with
explicit interfaces can later be integrated.

\subsection{Current state: separate layers}
\label{sec:current}

The models that have reached practice were each built for one task and validated prospectively for it, and the few that span two layers were joined for that task alone (Supplementary Table~\ref{tab:systems}). In
2008 the US Food and Drug Administration accepted a glucose--insulin simulator, built on a population of
virtual patients, in place of animal experiments for a specific preclinical evaluation of closed-loop
insulin delivery \cite{kovatchev2009,dallaman2014}. Mechanistic glucose models have since been fitted to individual records and used to replay the same days under different
insulin doses or exercise \cite{cappon2023,deichmann2023}. In acute stroke,
two randomized trials used brain imaging to select patients for thrombectomy up to 24 hours after they
were last known to be well. Both found better functional outcomes, and guidelines changed accordingly
\cite{nogueira2018,albers2018,powers2018}. In a randomized trial, an anatomical heart
model derived from CT shortened ablation procedures for ventricular tachycardia \cite{ineurheart2026}. Among the models that span two layers, a patient-specific model of portal hemodynamics, informed in part by flow measured during the operation, predicted portal pressure after
liver resection in a prospective cohort of 47 patients \cite{golse2021}. Electrophysiological
simulations on each patient's own heart have guided ablation planning in small prospective series
\cite{boyle2019,twinvt2026}.

Data-driven models are trained on larger and more varied data, but have mostly been validated on past
records. In the interactive layer,
simulated consultations have been used to develop a diagnostic agent \cite{tu2025}. Benchmarks in which
agents gather information step by step have taken the evaluation of clinical AI beyond fixed questions
\cite{schmidgall2024agentclinic,nori2025sdbench}, and proposals extend it to the whole course of care
\cite{mehandru2024,luo2026}. Generative models trained on records across diseases simulate the sequence of a
patient's care events, such as orders, results and interventions, over long horizons \cite{mu2026}, and surgical video world models have been used to evaluate robot control policies and to generate
training data for them on benchtop tasks \cite{cosmossurg2025,surgworld2025}. In the structural layer, deep-learning models predict the final infarct
given whether reperfusion was achieved, and outperform threshold and mismatch methods on recorded cases
\cite{debs2021,yang2026}. In the dynamic layer, generative models trained on large cohorts project the
onset of many diseases over years, as recorded under usual care \cite{shmatko2025}, and another, trained
on continuous glucose monitoring, predicts a person's glucose response to food
\cite{lutsker2026gluformer}.

Before these models can inform a decision, they must predict what would follow each option, not
only what followed the option taken. A stroke team deciding whether to attempt thrombectomy needs the
infarct to expect if they try, allowing for the chance that blood flow is not restored. The infarct models instead predict it once it is known whether flow was restored. Because each recorded patient
shows the outcome of only one choice, predictions for the other cannot be checked patient by patient.
Likewise, the multi-disease models estimate prognosis under the care patients happened to receive, not
under each option being compared. Simulated patients and scenes
respond to an agent's actions by design, but how faithfully they respond, especially to actions that
clinicians rarely take, has yet to be measured.

\subsection{Near term: coupled layers}
\label{sec:near}
In the near term, the layers are coupled around one clinical decision at a time. Multiscale physiology
has long joined models of cells, tissues and organs through defined interfaces
\cite{hunter2003,viceconti2016}. What is new is that the layers may be learned from data across patients
rather than written by hand. A coupling also includes the interactive layer, because what happens in
care changes what the other layers must predict: along the dashed path of Fig.~\ref{fig:architecture}a,
chemotherapy or biliary drainage before surgery changes the function that the dynamic layer predicts
for the remnant.

An interface is the hand-off between two layers. It passes on the patient's state at a given moment,
the time and the action taken, so that every layer describes the same patient under the same action.
For example, if the resection is extended during the operation, the structural layer recomputes the remnant from what was actually removed, and
the dynamic layer predicts the function of that remnant rather than of the planned one. Each interface
also passes on its uncertainty, so that a remnant whose volume is known only approximately yields a
range of predicted function rather than a single value.

Coupling stays limited to one decision at a time for two reasons. The first is data. A coupling is
trained and checked on patients measured in every layer it joins, and such patients are found mainly
where one decision is documented across layers, as in liver resection, where preoperative imaging,
intraoperative portal pressure and postoperative liver tests can be linked in the same patient. The second is that errors compound.
Each interface passes on the error of the layer before it, and the parameters that link two layers are
often hard to identify from the data available. Both problems grow with every layer and decision
added, and are easiest to control when the coupling serves one decision with a measured outcome.

A coupled model also predicts intermediate results, such as the remnant's volume and the portal
pressure, and each can be measured and checked on its own. If a coupled model mispredicts liver failure, its remnant can be compared with the postoperative scan and its
portal pressure with the pressure measured at the end of the resection. The first result along the chain that is off shows where to start looking for the error. A model trained only to predict liver failure offers no such
check. Disagreement between layers likewise reveals an error, but agreement does not rule one out: a
reconstruction and a flow model built on the same mis-segmented vessel agree with each other and are
both wrong.

\subsection{Medium term: integrated layers}

Couplings built one decision at a time do not add up to a model of the patient. A course of care is a
sequence of decisions on the same person. In a person with diabetes, kidney disease and heart failure,
one drug choice acts on all three \cite{deboer2022}, and it changes the kidney function and fluid
balance from which the next adjustment must start. Couplings built for separate decisions can pass data
to one another, but nothing ensures that they represent this person's condition, past treatment and
cumulative response in the same way. Language models with medical knowledge alone already struggle to
keep a consistent patient state over sequences of interventions \cite{mu2026}.

In the medium term, the layers are therefore integrated: trained together on many patients rather than
linked one decision at a time. Where two layers predict the same thing, such as the volume of the
remnant, training penalizes any disagreement between them. All three layers are computed from one
internal state of the patient, which every action updates and which carries over from one decision to
the next. This state is the shared representation beneath the layers, until now only a common starting
point. Each layer is still checked separately against its own discipline, but what the layers share is the
patient.

Integration comes after coupling because it learns from what coupling leaves behind: data from
patients measured across several layers and decisions, and mechanistic modules whose constraints can be kept as checks on
the shared state. Instantiated as patient twins, virtual populations and hospital twins, the integrated
model becomes the endgame.

\section{Endgame: digital twins at scale}
\label{sec:twin}

In the endgame, every person can have a digital twin of their own: the integrated model calibrated to
them, covering the whole body over a lifetime and kept up to date as their data arrive
(Fig.~\ref{fig:roadmap}, long term). Run forward under each candidate
treatment, it gives that person a prognosis at every horizon that matters, from the days after an
operation to the decades of a chronic disease.

Diabetes shows what such a twin would do over decades. For someone with diabetes, a change in what they eat enters through the interactive layer and alters
their glucose control in the dynamic layer. Over years, it changes the small vessels of the retina in
the structural layer and the function of the kidneys in the dynamic layer. Each screening result, a
retinal photograph or a test of kidney function, then updates the twin, so that its next forecast
starts from where this person actually is. Decisions about food, activity and treatment are made every
day, and their consequences unfold over years. For people living with chronic disease, a twin would act
as a navigation system for health, showing where each choice leads before it is made. A twin could also
serve people who are still well. Plasma proteins already allow the biological age of 11 major organs
to be estimated, so that a person's heart or kidneys can appear older than the person. For several
organs, such a gap is associated with a higher risk of that organ's diseases \cite{oh2023}. A twin could turn such estimates into warnings years before a diagnosis.

\subsection{A model that makes twins}

The idea of a digital twin is not new \cite{laubenbacher2024,nasem2024}. A main
obstacle has been scale. Twins can now be built in bulk: cardiac twins, with anatomy reconstructed from MRI
and electrophysiology calibrated to the electrocardiogram, have been made for more than 3,400 UK Biobank
participants \cite{qian2025}. Another has been calibration, setting each person's
parameters: simulation-based inference, which learns from simulations to map data to model parameters,
can make it fast enough to update a twin as data arrive \cite{cranmer2020}. Each such effort, however, serves one organ and one question.

A cardiac twin can now be copied to thousands of people, but a different disease or decision still
calls for a new model. A world model is learned once across many patients, and a twin is made by
calibrating it to a new patient and updating it as that patient's data arrive
(Fig.~\ref{fig:architecture}b). The twin is the instance, and the world model is the machine that makes it. Sampling from it instead of calibrating it yields a virtual population of plausible patients, and populating it with a hospital's patients, staff and resources, and with the arrivals and workflows
that move them, yields a hospital twin, a model of the care setting in which a patient twin's advice is
acted on. The endgame is therefore not one twin but one model with
three instances: a twin for any patient, a population for any trial and a hospital twin on which
changes in how care is organized can be tried.

\subsection{Questions a twin can answer}
\label{sec:twinanswers}

Two kinds of question can be put to a twin. Before treatment, a clinician asks which option offers
better expected outcomes for a patient with this history: before a liver resection, for example, which
resection line gives this patient the better prognosis. That is a comparison of interventions. After
treatment, once the outcome is known, a different question arises: what would have happened to this
same person under the other treatment? If the patient developed liver failure, would a smaller
resection have avoided it? That is an individual counterfactual \cite{bareinboim2022}. In Pearl's
causal framework \cite{pearl2009} it is answered
in three steps: \emph{abduction} infers the person's unobserved factors from what happened,
\emph{action} changes the treatment, and \emph{prediction} runs the model forward with those factors
held fixed. A twin can answer this second kind of question only if its calibration performs abduction, inferring
the unobserved factors from this patient's history and carrying them into the alternative treatment.

Each kind of question has its own limit. A comparison of interventions needs the effect of each
treatment, but models trained on clinical records see treatments that were given for a reason, and
that reason also affects the outcome. Changing a model's treatment input is therefore not the same as
estimating a treatment's effect. Causal inference can estimate such effects from records, for instance by
emulating a target trial, but only under assumptions that the data cannot fully check
\cite{hernan2016}. A counterfactual cannot be checked for any one person, because the
outcome under the unchosen treatment is never observed. What can be checked is the twin's forecast under the
treatment actually given: a predicted pressure against the one measured in this patient, a predicted
risk only across many patients. Whether choosing by the twin helps patients has
to be shown, as it is for any treatment, in trials against usual care.

\section{Applications}
\label{sec:applications}

\begin{figure}[t]
  \centering
  \includegraphics[width=\textwidth]{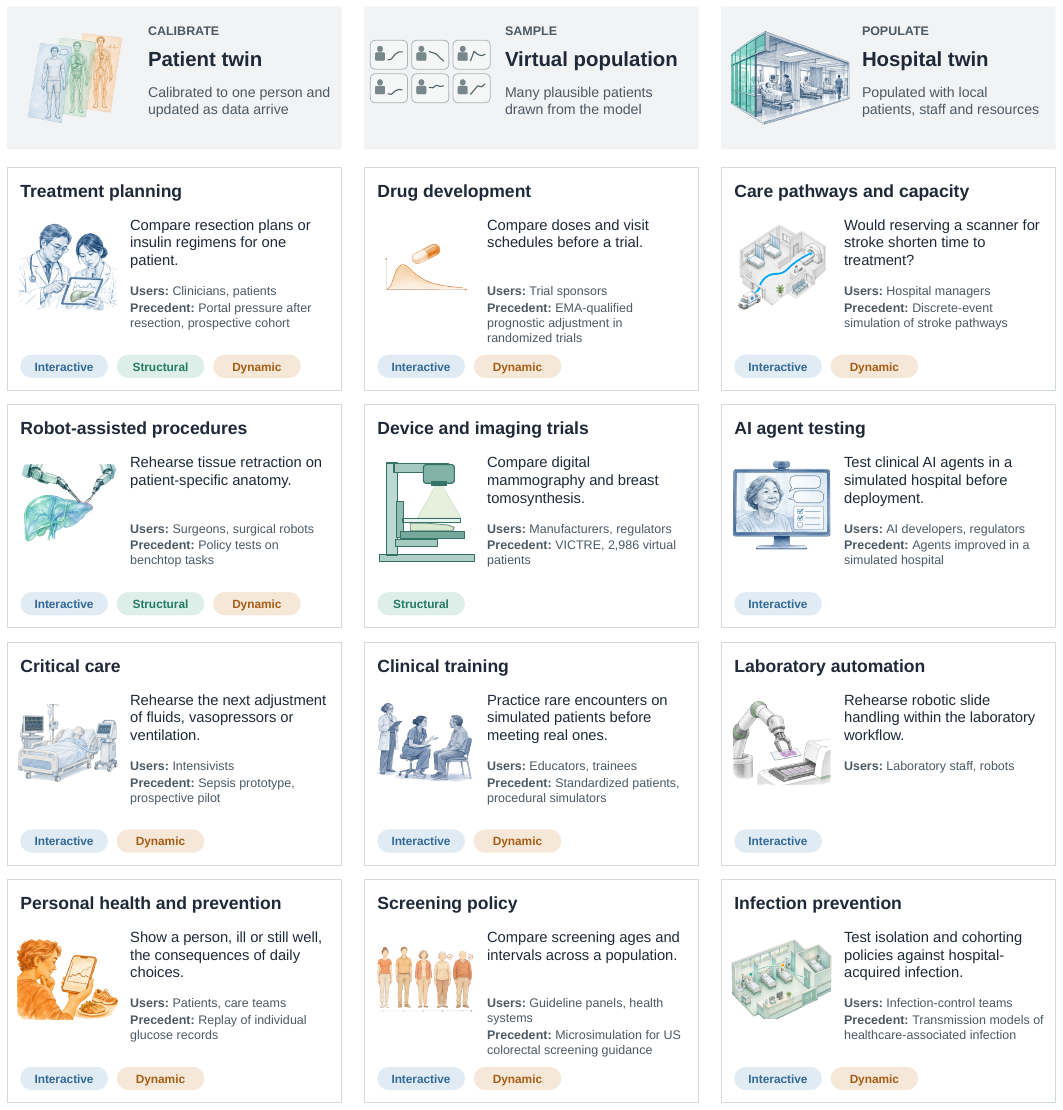}
  \caption{\textbf{Applications of a medical world model.} Columns correspond to the
  three instances in Fig.~\ref{fig:architecture}b: a patient twin calibrated to one person, a virtual
  population sampled from the model, and a hospital twin populated with local patients, staff and
  resources. Each card gives an example task, its main users and, where one exists, a
  precedent discussed in the text. Colored tags mark the layers on
  which each example chiefly depends. EMA, European Medicines Agency; VICTRE,
  Virtual Imaging Clinical Trial for Regulatory Evaluation.}
  \label{fig:applications}
\end{figure}

Patient twins, virtual populations and hospital twins answer different questions (Fig.~\ref{fig:applications}).
A patient twin projects outcomes under candidate actions from one person's history. A virtual population asks how a trial, a device, a screening policy or a trainee would perform across many patients. A hospital twin
makes staff, equipment and queues part of the state, and asks how care should be organized. Narrow
versions of each instance already exist, each built for one use from models of one or two layers
\cite{golse2021,badano2018,monks2012}.

\subsection{Patient twins}

\runin{Treatment planning}A patient twin would let a team compare candidate treatments for one person by
their predicted consequences: alternative resection lines before liver surgery, ablation targets for
ventricular tachycardia, insulin regimens for a person with diabetes. Each precedent so far serves one
decision with one model, such as models of portal pressure after liver resection and of
ablation targets in the heart \cite{golse2021,boyle2019,twinvt2026}. Treatment planning is where
coupling is likely to begin, and a twin would extend it by setting the options side by side,
with the prognosis for each read at the horizons that matter.

\runin{Robot-assisted procedures}A surgical robot could rehearse a step, such as retracting a liver
lobe, on the patient's reconstructed anatomy before performing it. Without coupling, a convincing
operative view could accompany an implausible tissue response.
Autonomous systems have performed steps of an operation on tissue outside the body \cite{kim2025srth},
and policies trained in simulation have carried out assistive steps in a live animal \cite{long2025surgical}.
Surgical video world models have so far been used to evaluate and train robot control only on
benchtop tasks \cite{cosmossurg2025,surgworld2025}.

\runin{Critical care}In intensive care, the next adjustment to fluids, vasopressors or ventilation
depends on how the patient responded to the last one. A twin updated from monitoring and
laboratory data could rehearse the next adjustment before it is made. A pilot prototype that linked organ systems through causal graphs and simulated treatment effects was checked prospectively on 145 observations in a convenience sample of 29 patients with sepsis,
during the first 24 hours after admission to intensive care \cite{lal2020}.

\runin{Personal health and prevention}A twin could show a person, ill or still well, the consequences
of daily choices about food, activity and treatment before they are made. Replay models that re-run a person's own glucose records under alternative
inputs anticipate this use \cite{cappon2023}.

\subsection{Virtual populations}

\runin{Drug development}In drug discovery, virtual-cell models aim to predict cellular responses to
perturbation \cite{bunne2024,noori2026}. As the cellular scale of the dynamic layer, they could help
prioritize candidates. Mechanistic models have also entered drug safety: under the Comprehensive in vitro
Proarrhythmia Assay initiative, a human cardiomyocyte model driven by in vitro ion-channel data was
assessed on independent drugs for regulatory prediction of proarrhythmic risk \cite{li2019cipa}. In
clinical development, a trial designer could use a virtual population to compare doses or visit
schedules and to see which patients each design would underrepresent. The dynamic layer would model
exposure and response, and the interactive layer would matter when adherence or missed visits change the
outcome. Models already support trial analysis: in 2022 the European Medicines Agency qualified PROCOVA,
which uses a model's prediction of each enrolled patient's outcome under the control condition as a
baseline covariate, alongside rather than instead of a control arm, in randomized phase 2 and 3 trials
with continuous outcomes \cite{procova2022}. The ICH M15 guideline sets out how such model-informed
evidence should be planned, evaluated and documented \cite{ichm15}.

\runin{Device and imaging trials}In the VICTRE trial, investigators simulated 2,986 patients, two
breast-imaging systems and computational readers. The simulation favored tomosynthesis over digital mammography for lesion detection, a result the
authors judged consistent with the comparator clinical trial \cite{badano2018}. Here anatomy and acquisition physics do most of the work, but evaluating an implant
under changing blood flow would also require the dynamic layer.

\runin{Clinical training}A simulated patient can disclose a symptom only when asked, and a
simulated test can return its result only after a delay. Sampling many such patients gives clinicians repeatable practice and assessment
on encounters they may rarely see, extending what standardized patients and simulators already provide \cite{barrows1993,issenberg2005}.

\runin{Screening policy}Microsimulation models that follow simulated cohorts through the natural history
of a cancer have long informed screening guidelines. For the 2021 update of the US recommendations on
colorectal cancer screening, three independent models compared strategies by life-years gained and
colonoscopy burden, and supported starting screening at age 45 for adults at average risk \cite{knudsen2021}. A virtual population
drawn from a world model would let one model serve such comparisons across diseases, including those
that have no dedicated model.

\subsection{Hospital twins}

\runin{Care pathways and capacity}A hospital twin populated with local arrival rates, staffing and scanner
availability could test whether reserving a scanner for suspected stroke shortens time to treatment.
Discrete-event simulation has long estimated how much shorter in-hospital delays would benefit
patients with stroke \cite{monks2012}. A twin kept up to date with the hospital's own arrivals and
rosters could also show whose scans the reservation would delay, and what that delay would mean for
them, before staffing or routing policies change.

\runin{AI agent testing}Before an AI agent is deployed, it can be run through a simulated hospital in
which patients disclose information, tests take time and other staff act. Agents have improved through practice in such environments \cite{li2024agenthospital}.

\runin{Laboratory automation}A twin of the pathology laboratory could rehearse a robot moving a slide
from a stainer to a scanner. The interactive layer would track the robot's grasp, the order of steps and
the hand-offs between people and robots.

\runin{Infection prevention}A hospital twin in which patients, staff and wards are part of the state
could test isolation, cohorting or screening policies against hospital-acquired infection before they
are introduced. Transmission models have long been used for such questions, most often to evaluate
infection control \cite{vankleef2013}. What a hospital twin would add is to stay up to date with the
hospital's current patients and to carry an acquired infection through to each patient's clinical
course.

\section{Open challenges}
\label{sec:challenges}

Medical world models share the familiar challenges of medical AI, such as representativeness of data
and the regulation of software that changes after deployment. Privacy and fairness take a sharper form
when a model holds a forecast of a person's future. Five challenges are particularly consequential for medical world models.

\subsection{Learning when treatment choices are constrained}
In robotics and games, an agent can act freely in its environment, real or simulated, and gather new
data where its own world model is weakest. In medicine, exploring treatment choices is bounded by
equipoise, genuine uncertainty over which option is better, and by the protections of a clinical
trial. Clinical records hold only the actions clinicians chose, for reasons that also shape
the outcome, so a model trained on them may learn how care is delivered rather than how patients respond. Treatment
policies for sepsis learned from intensive-care records show the difficulty: they could be evaluated
only on records of the same kind, and such evaluations can be unreliable
\cite{komorowski2018,gottesman2019}. The records are least informative about treatment choices that clinicians rarely made.
The constraint that makes world models necessary in medicine is also what makes them hard to learn.
Trials, registries, cohorts with planned repeated measurements and mechanistic knowledge supply what
routine records cannot, and the structural and dynamic layers are where mechanistic knowledge attaches. Whether data-driven models can recover individual mechanisms from such data is still an open
question.

\subsection{Validating without individual ground truth}
Because the outcome of an untaken action is never observed, validation
combines agreement with held-out trajectories, prospective accuracy and, in the end, trials of
model-guided care. Each is judged for the use the model will serve, as regulators already do for
computational models of devices \cite{fda2023credibility}. A simulated patient used to score agents can be checked more directly,
against standardized patients interviewed in the same way. Environments used to train agents need a further check,
because an agent optimized against a learned model is drawn toward the states in which the model
errs, and experience generated by a model is reliable only near the data the model was trained on
\cite{janner2019}. A simulator should therefore be checked where the agent's policy takes it, not only on
held-out records. For embodied agents
the gap between simulation and reality is also physical: a robot control policy that succeeds in a simulated operative field must be
confirmed on real instruments and tissue.

\subsection{Controlling error over long horizons}
\label{sec:horizons}
Medical decisions are judged over months and years, far beyond the horizons over which world models in
games and robotics are usually trusted, and errors accumulate as a simulation runs. A prognosis at a
year is useful only if its uncertainty is calibrated for each endpoint and horizon that matters clinically, and a review of medical world models identifies calibration over whole trajectories as a gap
\cite{qazi2025}. New observations can pull a twin back toward the patient, provided that updates keep pace with the
data. Weather forecasting does this routinely by data assimilation, merging new observations into a
running model.
Between observations, a model can still be checked for consistency with itself: from the same starting
state and under the same plan of care, one 48-hour rollout and two successive 24-hour rollouts should
yield compatible distributions of outcomes.

\subsection{Agreeing on standards across disciplines}
Each layer is validated by a different community, with its own data, methods and standards of proof:
clinicians and behavioral scientists for the interactive layer; radiologists, pathologists and
engineers for the structural layer; physiologists and pharmacologists for the dynamic layer. A coupled model needs shared definitions of the states and actions that pass between layers, such as what counts as the resection performed or the dose delivered, which a review of medical world models finds under-specified \cite{qazi2025}. It also needs a shared way of qualifying its components and their interfaces, and a record of which
component and version informed a decision: a changed pressure estimate before a resection should be
traceable to a revised vessel segmentation, a different resection line or a new flow model, because
each calls for a different correction. Finally, it needs a clear answer to who is responsible when a
rehearsed decision goes wrong: the developer of a component, the team that coupled the components, or
the clinician who acted on the result.

\subsection{Protecting the person behind the twin}
\label{sec:person}
A lifelong twin is more than a health record: it holds a forecast of a person's future risks. It raises the question of which future uses an initial consent covers, and when consent must be renewed. A forecast that helps a patient could also harm them in the hands of an insurer. Who
may query a twin, and for what, has to be settled before twins are built at scale. A forecast also has
to be communicated: a person told of a likely decline needs to know how uncertain it is and what can
still be changed. Twins could also widen inequality, if only some people have access to them or if
patterns found across many twins are used to sort people into groups \cite{bruynseels2018}.

\section{Conclusion}

As medical AI moves from seeing and speaking to acting, its agents need an environment in which to learn from the consequences of their actions. Medicine already divides its knowledge into practice, form and function
and has long built simulators for parts of each, and recent world models can learn such simulators at scale. The
three-layer architecture we propose joins what medicine has built to what AI can now learn. The roadmap follows from it: couple the layers around decisions that span them, then integrate them
into one state learned across patients and decisions. The endgame is one model instantiated as a twin
for each person, as virtual populations for trials and as a twin of the hospital in which care is
given. Treatments would then be tried on a model of the patient before they are given to the patient.

\bibliographystyle{unsrtnat}
\bibliography{refs}

\clearpage
\section*{Supplementary information}
\addcontentsline{toc}{section}{Supplementary information}
\captionsetup[table]{name=Supplementary Table}
\setcounter{table}{0}

\begin{table}[H]
\caption{\textbf{Glossary.} Terms used across AI and medicine in this Perspective.}
\label{tab:glossary}
\small
\setstretch{1.0}
\begin{tabularx}{\textwidth}{@{}L{3.2cm}Y@{}}
\toprule
\textbf{Term} & \textbf{Meaning in this Perspective} \\
\midrule
\textbf{World model} & A model that predicts how the state of an environment changes over time and in response to actions, and what can be observed of it. \\ \rowsep
\textbf{State} & The description of a patient or a care environment at one moment, from which future states are predicted. \\ \rowsep
\textbf{Action} & Anything that can be chosen and that changes the state: a question, a test, a drug, an operation, a robot motion, a change in behavior. \\ \rowsep
\textbf{Agent} & An AI system that takes actions, such as asking questions, ordering tests or moving an instrument, and that can use a world model to train, plan or be tested. \\ \rowsep
\textbf{Observation} & What can be seen or measured of the state, such as a finding on examination, a test result or a camera view; a world model predicts observations as well as states. \\ \rowsep
\textbf{Policy} & The rule by which an agent chooses its actions; for a robot, its control policy. \\ \rowsep
\textbf{Rollout} & A simulated sequence of states produced by running a model forward under a sequence of actions. \\ \rowsep
\textbf{Mechanistic model} & A model that encodes known physical, chemical or biological mechanisms as equations, such as conservation of flow or drug clearance, so that its variables and parameters have physical meaning. \\ \rowsep
\textbf{Data-driven model} & A model whose input--output relation is estimated from data rather than written down from mechanism; a hybrid model combines the two, for example by learning the parameters or residuals of a mechanistic model. \\ \rowsep
\textbf{Prognosis} & The predicted outcome for a patient at a stated horizon. Most prognostic models predict it under the care such patients usually receive; a world model predicts it under a specified treatment. \\ \rowsep
\textbf{Prognosis under an intervention} & The predicted outcome if a specified treatment were given; estimating it requires causal assumptions as well as data. In a world model, it is a rollout under that treatment, read as clinical endpoints. \\ \rowsep
\textbf{Coupling} & Passing state between layers through defined interfaces, so that they describe the same patient at the same time under the same action; built one decision at a time. \\ \rowsep
\textbf{Integration} & Learning the layers jointly so that each is computed from one shared state of the patient, learned across patients and decisions. \\ \rowsep
\textbf{Calibration (to a patient)} & Fitting a general model to one individual's data so that its predictions concern that individual. \\ \rowsep
\textbf{Calibration (of predictions)} & Agreement between predicted probabilities or ranges and the outcomes that occur. \\ \rowsep
\textbf{Patient twin} & An individual digital twin: a world model calibrated to one person and kept up to date as new data arrive. \\ \rowsep
\textbf{Virtual population} & A set of plausible patients sampled from a world model, used to study a trial, device or training task across a population. \\ \rowsep
\textbf{Hospital twin} & A world model populated with a particular care setting's patients, staff, resources and pathways and kept up to date as they change. \\ \rowsep
\textbf{Counterfactual} & What would have happened to this individual under a different action, given everything that actually happened (Section~\ref{sec:twinanswers}). \\
\bottomrule
\end{tabularx}
\end{table}

\clearpage
\begin{table}[H]
\caption{\textbf{Elements of the three layers.}}
\label{tab:layers}
\footnotesize
\setstretch{1.05}
\begin{tabularx}{\textwidth}{@{}L{2.5cm}YYY@{}}
\toprule
 & \textbf{Interactive} & \textbf{Structural} & \textbf{Dynamic} \\
\midrule
\textbf{Counterpart in medicine} & Practice: clinical and procedural skills & Form: morphology & Function: physiology and disease course \\
\rowsep
\textbf{State} & Dialogue, care events, pathway position, behavior and context, instrument state
 & Geometry and material properties of organs, vessels and lesions
 & Physiological variables, organ function and ageing, drug concentrations, disease state \\
\rowsep
\textbf{Actions and inputs received} & Questions, plans, orders, advice on diet and activity; instrument and robot motions
 & Resection, ablation, implantation and embolization, as performed
 & Drugs and nutrition, as delivered; boundary conditions set by structural change \\
\rowsep
\textbf{Observable quantities} & Complaints, reports, the operative view
 & Imaging, pathology
 & Laboratory values, monitoring curves, clinical outcomes over follow-up \\
\rowsep
\textbf{Checked against} & Clinical convention, recorded care, observed behavior
 & Anatomical knowledge, imaging (including postoperative) and mechanics
 & Physiology and pharmacology; laboratory and monitoring data \\
\rowsep
\textbf{Modeling traditions} & Language and symbolic models; video world models for embodied agents; simulation-based education; operations research
 & Three-dimensional spatial models; physical simulation; image-based biomechanics and hemodynamics
 & Physical simulation and computational physiology; image-based hemodynamics; pharmacometrics; disease-progression models; learned dynamics \\
\rowsep
\textbf{Existing foundations} & Simulated patients, procedural simulators, trajectory models, surgical video models
 & Segmentation and reconstruction, preoperative planning, mechanical simulation
 & Pharmacokinetic and pharmacodynamic models, glucose simulators, flow simulation, physiological models \\
\bottomrule
\end{tabularx}
\end{table}

\clearpage
\begin{table}[H]
\caption{\textbf{Modeling traditions and the layers they relate to.} The upper block
lists approaches that recur across surveys, essays and position papers on world models, which group them in different ways \cite{ding2025survey,xing2025,sail2026,wang2026,li2026taxonomy}. Role follows Li's functional categories (render, simulate), with language and represent marking further modeling choices, as in Fig.~\ref{fig:schools}. The lower block lists modeling traditions from medicine and engineering. Many
methods span more than one layer. Where two are given, the first is the one each relates to most directly.}
\label{tab:traditions}
\footnotesize
\setstretch{1.05}
\setlength{\tabcolsep}{4pt}
\begin{tabularx}{\textwidth}{@{}L{3.3cm}YL{1.5cm}L{2.2cm}L{2.8cm}@{}}
\toprule
\textbf{Tradition} & \textbf{What it predicts} & \textbf{Role} & \textbf{Layer} & \textbf{Representative work} \\
\midrule
\multicolumn{5}{@{}l}{\color{mwmaccent}\textbf{\textit{World modeling in AI}}} \\[1.5pt]
Language and symbolic models & Next state of a task described in words or formal symbols & Language & Interactive & \cite{hao2023rap,wong2023word} \\ \rowsep
Video world models & Images or future frames conditioned on context, actions or prompts & Render & Interactive (observations for embodied agents) & \cite{bruce2024genie,hu2023gaia,wang2024worlddreamer,wang2026emu3,cosmos2025} \\ \rowsep
Spatial models & Three-dimensional scenes and novel views & Render, represent & Structural & \cite{mildenhall2020nerf,kerbl2023,wang2024dust3r} \\ \rowsep
Physical simulation and learned emulators & Evolution of physical state from equations or learned transitions & Simulate & Structural, dynamic & \cite{todorov2012mujoco,raissi2019pinn,bi2023pangu} \\ \rowsep
Latent predictive architectures & Masked regions or future states in a learned representation space & Represent & Shared representation & \cite{lecun2022,assran2023ijepa,assran2025vjepa2} \\ \rowsep
Latent dynamics models from model-based reinforcement learning & Next latent state after an action, used by an agent to plan & Represent, simulate & Shared representation, dynamic & \cite{ha2018,schrittwieser2020muzero,hansen2024tdmpc2,hafner2025} \\
\groupsep
\multicolumn{5}{@{}l}{\color{mwmaccent}\textbf{\textit{Modeling in medicine and engineering}}} \\[1.5pt]
Standardized patients and simulation-based education & Responses of a patient or simulator to a clinician's actions & Simulate & Interactive & \cite{barrows1993,issenberg2005} \\ \rowsep
Operations research and health-system simulation & Queues, delays, bed occupancy along care pathways & Simulate & Interactive & \cite{brailsford2009,gunal2010,monks2012} \\ \rowsep
Image-based biomechanics and hemodynamics & Deformation, stress and flow in patient-specific geometry & Simulate & Structural, dynamic & \cite{taylor2013} \\ \rowsep
Computational physiology & Organ and system function from cell to whole body & Simulate & Dynamic, structural & \cite{hunter2003,viceconti2016,niederer2019,golse2021} \\ \rowsep
Pharmacometrics and physiologically based pharmacokinetics & Drug exposure and response in individuals and populations & Simulate & Dynamic & \cite{sheiner1997,zhao2011pbpk,ichm15} \\ \rowsep
Disease-progression modeling & Order and timing of disease events over years & Simulate & Dynamic & \cite{jedynak2012,young2018,shmatko2025} \\ \rowsep
Systems and cell biology & Cellular responses to perturbation & Simulate & Dynamic (cellular and molecular scales) & \cite{bunne2024} \\
\bottomrule
\end{tabularx}
\end{table}

\clearpage
\begin{table}[H]
\caption{\textbf{Representative existing systems.} Systems that each do part of what a medical world model would do.}
\label{tab:systems}
\scriptsize
\setstretch{1.0}
\setlength{\tabcolsep}{4pt}
\begin{tabularx}{\textwidth}{@{}L{4.2cm}L{2.2cm}YL{3.2cm}@{}}
\toprule
\textbf{System} & \textbf{Layers} & \textbf{What it does} & \textbf{Study design} \\
\midrule
\multicolumn{4}{@{}l}{\color{mwmaccent}\textbf{\textit{Interactive layer}}} \\[1.5pt]
Diagnostic agent trained partly in simulated consultations \cite{tu2025} & Interactive
 & History-taking and diagnosis & Randomized, blinded comparison with primary care physicians in simulated text consultations \\ \rowsep
Simulated hospital with evolving agents \cite{li2024agenthospital} & Interactive
 & Agents improve on simulated encounters and medical question answering & Simulation \\ \rowsep
Clinical environment simulator \cite{luo2026} & Interactive (with patient engine)
 & Proposes a framework for evaluating sequential clinical decisions & Architecture proposal \\ \rowsep
Trajectory model of health records \cite{mu2026} & Interactive
 & Simulates a patient's course under recorded interventions & Retrospective \\ \rowsep
Surgical video world model for policy evaluation \cite{cosmossurg2025} & Interactive (instrument)
 & Evaluates robot policies before they are run & Simulated rollouts compared with benchtop robot runs \\ \rowsep
Surgical video world model for policy learning \cite{surgworld2025} & Interactive (instrument)
 & Generates training data for robot policies from surgical video & Preprint; benchtop tasks \\
\groupsep
\multicolumn{4}{@{}l}{\color{mwmaccent}\textbf{\textit{Structural layer, alone or with the dynamic layer}}} \\[1.5pt]
Navigation-assisted orbital decompression \cite{zhang2023orbitnav} & Structural
 & Registers the CT plan to the operative field & Retrospective cohort of 227 orbits \\ \rowsep
Liver resection model \cite{golse2021} & Structural, dynamic
 & Predicts postoperative portal hemodynamics & Prospective cohort of 47 patients; partly informed by intraoperative flow \\ \rowsep
Imaging selection for stroke thrombectomy \cite{nogueira2018,albers2018} & Structural, dynamic
 & Selects patients 6--24\,h after last known well by clinical--core mismatch (DAWN) or 6--16\,h by perfusion--core mismatch (DEFUSE~3) & Two randomized treatment trials in selected patients; guidelines revised \cite{powers2018} \\ \rowsep
Deep-learning prediction of final infarct \cite{debs2021,yang2026} & Structural
 & Predicts infarct in reperfused and non-reperfused patients & Retrospective \\ \rowsep
Ophthalmic prognostic world model \cite{yan2026orbit} & Structural
 & Imagines retinal anatomy under alternative treatments & Retrospective \\ \rowsep
Heart model for ventricular arrhythmia ablation \cite{twinvt2026} & Structural, dynamic
 & Plans ablation targets & Prospective series \\ \rowsep
AI-derived heart model for ablation \cite{ineurheart2026} & Structural
 & Locates scar to guide ablation & Randomized trial; shorter procedures \\ \rowsep
Atrial model for fibrillation ablation \cite{boyle2019} & Structural, dynamic
 & Plans ablation targets & Prospective series \\ \rowsep
Tumor model for embolization planning \cite{mewm2025} & Structural
 & Compares embolization plans & Retrospective \\ \rowsep
Tumor model for neoadjuvant therapy \cite{breasttwin2025} & Structural, dynamic
 & Forecasts response and compares schedules & Retrospective \\ \rowsep
Patient-specific valve implantation simulation \cite{fda2023tavi} & Structural
 & Predicts frame deformation of a selected transcatheter valve before implantation & US FDA 510(k) clearance \\
\groupsep
\multicolumn{4}{@{}l}{\color{mwmaccent}\textbf{\textit{Dynamic layer}}} \\[1.5pt]
Population simulator of glucose and insulin \cite{kovatchev2009,dallaman2014} & Dynamic
 & Tests closed-loop insulin controllers & US FDA accepted simulation for a specific preclinical use \\ \rowsep
Individual glucose replay models \cite{cappon2023,deichmann2023} & Dynamic & Re-run a person's own data under another therapy & In silico and retrospective case studies \\ \rowsep
Generative model of disease history \cite{shmatko2025} & Dynamic
 & Projects multi-disease trajectories & Large cohorts, external validation \\ \rowsep
Generative model of continuous glucose monitoring \cite{lutsker2026gluformer} & Dynamic
 & Forecasts glucose and its response to food & 19 external cohorts \\ \rowsep
Pharmacokinetic models \cite{fdapbpk2018,ichm15} & Dynamic
 & Inform dosing assessments in regulatory submissions & Regulatory guidance \\
\bottomrule
\end{tabularx}
\end{table}

\end{document}